\documentclass[letterpaper, 10 pt, conference]{ieeeconf}  

\IEEEoverridecommandlockouts    

\usepackage{graphics} 
\usepackage{epsfig} 
\usepackage{times} 
\usepackage{amsmath} 
\usepackage{amssymb}  
\usepackage{hyperref}
\usepackage{multirow} 
\usepackage{cite}
\usepackage{xcolor}

\usepackage{booktabs}
\usepackage[ruled,vlined,linesnumbered]{algorithm2e}

\title{\LARGE \bf
EARMS: Exploring Unknown Radio Fields via Active Mapping with Online Gaussian Splatting
}

\author{Zijun Che$^{1}$, Junning Liang$^{1}$, Jiashen Chen$^{2}$,
Xiaobo Liu$^{3,4}$, Chao Shen$^{3}$, Ximin Lyu$^{1}$, and Ye Xue$^{1}$%
\thanks{\textit{(Corresponding author: Ye Xue.)}}%
\thanks{$^{1}$Zijun Che, Junning Liang, Ximin Lyu, and Ye Xue are with
the School of Intelligent Systems Engineering, Sun Yat-sen University,
Guangzhou, China (e-mail: \texttt{\{chezj3, liangjn33\}@mail2.sysu.edu.cn},
\texttt{\{lvxm6, xuey57\}@mail.sysu.edu.cn}).}%
\thanks{$^{2}$Jiashen Chen is with the School of Computer Science,
Northwest University, Xi'an, China
(e-mail: \texttt{2022115102@stumail.nwu.edu.cn}).}%
\thanks{$^{3}$Xiaobo Liu and Chao Shen are with the Shenzhen Research
Institute of Big Data, Shenzhen, China
(e-mail: \texttt{shenchao@cuhk.edu.cn}).}%
\thanks{$^{4}$Xiaobo Liu is with The Chinese University of Hong Kong, Shenzhen, China
(e-mail: \texttt{xiaoboliu@link.cuhk.edu.cn}).}%
}

\begin{document}

\maketitle
\thispagestyle{empty}
\pagestyle{empty}


\begin{abstract}

Radio maps support reliable robot communication, but collecting
measurements is costly. Active radio mapping improves map accuracy
by selecting informative locations under a travel budget.
Existing methods often separate data collection from
model learning or rely on offline-trained priors.
We propose EARMS, a framework that couples online
Gaussian radio-field learning with active data acquisition.
Using a 3D Gaussian Splatting-based representation,
EARMS incrementally fits the current scene from
mission-acquired received radio signal strength (RSS) measurements.
An approximate expected information gain criterion
guides measurement selection, and local TSP planning
orders the selected locations to reduce travel distance.
To accommodate the different time scales of planning
and learning, EARMS maintains planning uncertainty
asynchronously by accounting for measurements awaiting
assimilation and recalibrating uncertainty when an
updated model is published.
Simulation and real-world UAV experiments demonstrate
the feasibility of EARMS.
In simulation, EARMS reduces RSS prediction
MAE by an average of 23.5\% across four simulated scenes relative
to the best-performing planning baseline in each scene.


\end{abstract}
\section{Introduction}


Radio maps provide spatial knowledge of wireless signal conditions,
enabling robots to assess communication coverage, plan communication-aware routes, and maintain reliable connectivity during operation~\cite{romero2022radio}. However, current construction of a radio map often relies on manually collected measurements, which require substantial time and labor and are difficult to repeat as environments change. Autonomous robotic
collection reduces this burden but remains constrained by mission
duration and travel budgets~\cite{semkin2021lightweight}.
These constraints motivate active radio mapping, in which robots
select measurement locations according to their expected
reconstruction benefit and travel cost.

Efficient active radio mapping requires directing limited acquisition
effort toward measurements that improve the current reconstruction.
Although recent frameworks have pursued efficient robotic radio
mapping, their approaches leave different gaps.  FERMI~\cite{luo2025fermi} improves autonomous collection through geometry-based coverage planning, but does not use reconstruction
feedback to adapt acquisition to the model's current information
needs. URAM~\cite{lu2025bayesian} uses uncertainty-aware reconstruction
to guide sampling, but depends on an offline-trained predictor.
Such training requires complete radio-map supervision, which is
costly to obtain from measurements, while deployment in propagation
conditions beyond the training distribution requires additional
validation. An efficient active mapping framework should learn the current
scene directly from mission measurements, reducing reliance on
prior radio-map training datasets. As the model is refined, it
should guide subsequent acquisition toward observations that
improve reconstruction under a limited travel budget.
To sustain this feedback loop throughout the mission, model
learning must be coordinated with planning and collection.

\begin{figure}[tbp]
\centering
\includegraphics[width=0.48\textwidth]{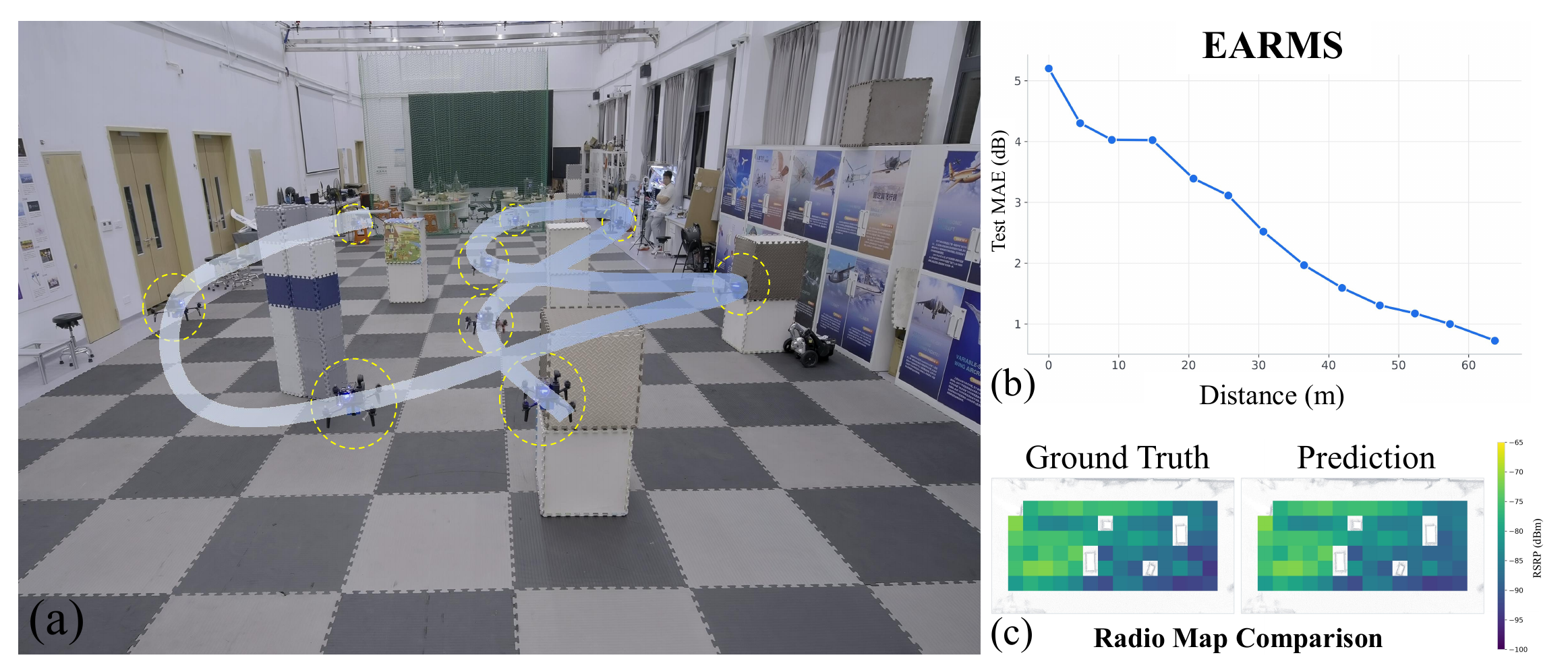} 
\caption{Active radio mapping with a UAV in the NLOS indoor environment: (a) RSRP measurement trajectory; (b) the MAE curves over the complete sampling process; (c) radio map comparison.}
\label{fig:realworld}
\end{figure} 

Implementing this feedback loop requires a radio-field
representation that supports incremental optimization
and efficient evaluation of candidate measurements.
Recent 3D Gaussian Splatting (3DGS)-based
methods~\cite{wen2025wrf,wang2026radcloudsplat}
represent radio propagation with a Gaussian radiation field and provide efficient, differentiable
signal prediction.
These properties support repeated candidate evaluation
and gradient-based model updates.
We therefore adopt a 3DGS-based radio-field representation
as the foundation of our framework.

 Beyond a suitable representation, our focus is on
coupling online radio-field learning with active
measurement acquisition throughout a robotic mission.
Sustaining this interaction requires addressing
three challenges. First, active planning must identify measurements
that improve reconstruction under a limited travel
budget.
However, RSS at unvisited locations is unavailable,
so their reconstruction benefit cannot be evaluated
directly.
The planner must therefore estimate candidate
measurement value from the current model and
acquired observations. Second, planning-selected measurements arrive
sequentially and are spatially uneven.
The radio-field model must learn from new observations
while retaining its fit to previously measured regions,
without repeatedly training on the entire accumulated
dataset. Third, the robot must frequently decide where to
measure next, while model learning requires
time-consuming iterative optimization.
Waiting for each model update interrupts acquisition,
whereas continuing with the previous model leaves
new measurements temporarily unassimilated.
The framework must therefore sustain planning during
training, account for these pending measurements,
and refresh planning uncertainty when an updated
model becomes available.

To address the aforementioned challenges, we propose
\textbf{EARMS}, 
 to the best of our knowledge the first framework
for continuous active robotic mapping of unknown
radio fields using a 3DGS model learned entirely
from mission-acquired measurements. The evolving 3DGS model guides measurement acquisition,
while newly acquired observations refine the model.
Asynchronous coordination allows this process
to continue during model optimization and planning.
The main contributions are summarized as follows.

1) We propose EARMS, a framework for active radio mapping
that learns the unknown radio field directly from
mission-acquired measurements without an offline-pretrained
radio-map predictor. The evolving model guides acquisition,
while new measurements refine the model.

2) An approximate EIG criterion for selecting
informative RSS measurements is proposed, which is combined  with local
TSP planning to account for travel distance.
The 3DGS-based radio-field model is incrementally trained 
using new observations and historical replay,
supporting learning from sequential, spatially uneven data.

3) An asynchronous coordination mechanism
that sustains acquisition during model optimization is proposed.
It updates planning uncertainty to account for measurements
not yet used in model training and recalibrates this
uncertainty when a new model is published.

4) We evaluate EARMS in simulation and on a physical UAV.
At 90\% of the full path budget, EARMS reduces MAE
by an average of \textbf{23.5\%} across four simulated
scenes relative to the best-performing planning
baseline in each scene.

\section{RELATED WORK}

\subsection{Radio Map Reconstruction Methods}

Radio map reconstruction methods include interpolation-based,
physics-based, and learning-based approaches. IDW~\cite{kuo2010discriminant} and Kriging~\cite{sato2020radio} estimate unmeasured signals through distance weighting and spatial
correlations, respectively. Ray tracing~\cite{bi2019engineering} models propagation using environmental geometry, but requires accurate scene and propagation information. Neural radio-field
methods instead learn signal characteristics from measurements.Inspired by NeRF~\cite{mildenhall2021nerf},
NeRF2~\cite{zhao2023nerf2} extends neural radiance
fields to radio-frequency prediction, while
FERMI~\cite{luo2025fermi} combines explicit direct-path
modeling with a neural multipath model.

Recent 3D Gaussian Splatting (3DGS)~\cite{kerbl20233d} methods
represent wireless propagation using explicit Gaussian primitives
for channel prediction and radio-field reconstruction~\cite{wen2025wrf,wang2026radcloudsplat, xue2026point}. Their efficient, differentiable prediction makes them suitable
for repeated candidate evaluation in active radio mapping. However, fitting an already collected dataset does not directly address sequential, spatially uneven mission observations, and deterministic predictions alone do not quantify candidate measurement value. 

\subsection{Autonomous Radio Data Collection}

 Autonomous radio data collection selects measurements
under travel constraints.
GP-based methods~\cite{polyzos2024bayesian,
popovic2020informative,shrestha2022spectrum}
use posterior uncertainty to guide sensing.
GraphBARC~\cite{chen2026learning} learns spatial
dependencies from acquired measurements, combines
analytical belief updates with periodic network training,
and evaluates multi-step sensing routes.
These methods support online radio mapping, but do not
explicitly address uninterrupted acquisition during
iterative model training.

FERMI~\cite{luo2025fermi} coordinates robots across region pairs to parallelize collection and reduce travel costs, but does not use reconstruction feedback to adapt acquisition. URAM~\cite{lu2025bayesian,lu2026active} combines an offline-trained Bayesian U-Net with uncertainty-aware graph planning. Measurements update its inputs, but not predictor parameters, leaving performance under unseen propagation conditions to be validated. In contrast, we update radio-field
parameters from mission measurements and use the evolving model to guide acquisition.


\subsection{Active Mapping with Radiance Fields}

 Active reconstruction with visual radiance fields
couples model learning with view selection.
FisherRF~\cite{jiang2023fisherrf} evaluates candidate
views through parameter information, while
GS-Planner~\cite{jin2024gs} and
HGS-Planner~\cite{xu2025hgs} integrate 3DGS reconstruction
with active planning.
Related work also studies uncertainty in Gaussian
representations~\cite{xue2026uncertainty,jia2026rendering,
chopra2026physgs,li2024variational,van2024variational}.
However, criteria designed for visual reconstruction
do not directly quantify the information provided
by RSS measurements about radio propagation.
Moreover, parameter-information scoring alone does
not account for measurements collected during training
or reconcile information accumulated under changing models.

\begin{figure*}[htbp] 
\vspace{5pt}
\centering
\includegraphics[width=0.98\textwidth]{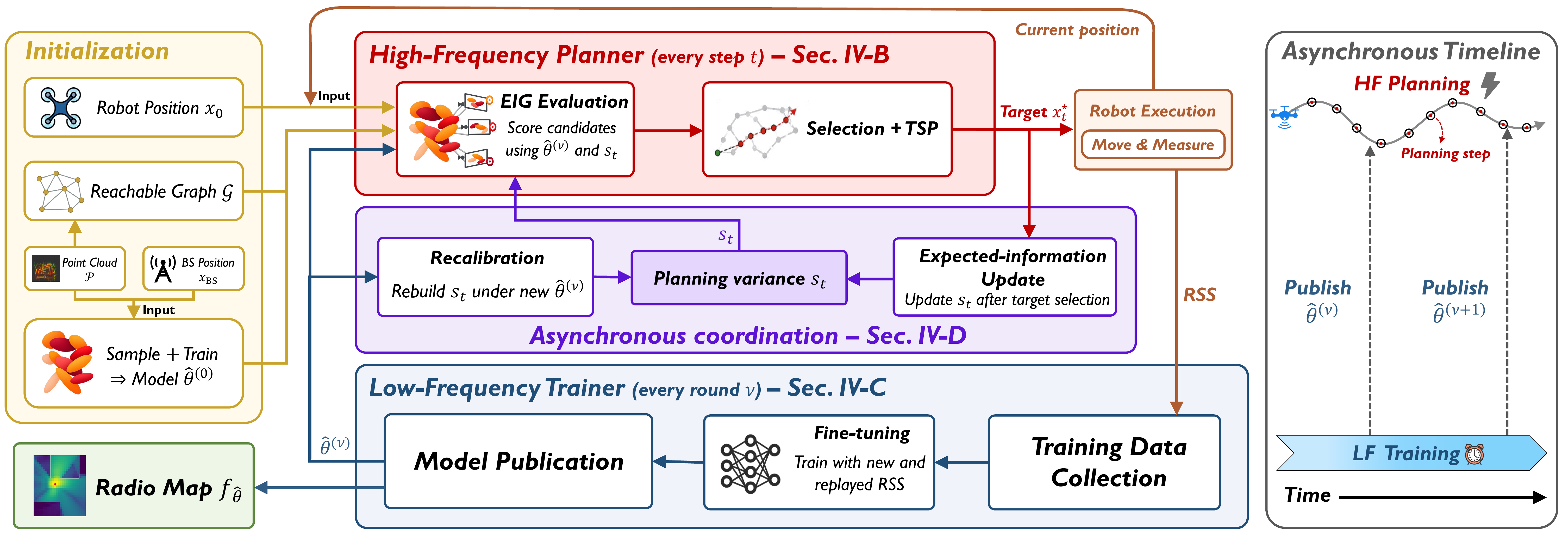} 
\caption{Overview of the \textbf{EARMS} framework. Initial RSS
measurements initialize the Gaussian radio-field model.
During active mapping, EIG-based measurement selection
and local TSP planning guide acquisition \textbf{(Sec.~IV-B)},
while collected measurements support incremental learning
with historical replay \textbf{(Sec.~IV-C)}. Asynchronous coordination
allows acquisition during model optimization and maintains
planning uncertainty through expected-information update and
recalibration after model updates \textbf{(Sec.~IV-D)}.}
\label{fig:pipeline}
\end{figure*}

\section{Problem Definition}
\label{sec:problem}

\subsection{Active Radio Mapping Problem}

We consider a mobile robot operating in an environment
with a known point-cloud map $\mathcal{P}$ and a fixed
radio base station at $x_{\mathrm{BS}}$. The robot starts
at $x_0$ and collects  received radio signal strength (RSS)
measurements under a path-length budget $L_{\max}$.
Let $t$ index planning steps and $x_t$ denote the
robot's location at step $t$.
The dataset $\mathcal{D}_t$ contains all RSS
measurements acquired before this step, with each
observation $z\in\mathbb{R}^{N_b}$,
where $N_b$ is the number of measurement channels. 

Let $f_\theta$ denote a parameterized radio-field model
whose prediction at location $x$ is
$f_\theta(x;\mathcal{P},x_{\mathrm{BS}})$.
Let $\nu$ index completed learning rounds, each of which
publishes updated parameters $\widehat{\theta}^{(\nu)}$.
We use $\widehat{\theta}$ to denote the latest published
parameters available at the current planning step.
The task outputs are the final learned model
$f_{\widehat{\theta}}$ and the executed measurement
path $\Xi$.

We formulate \textbf{active radio mapping} as two coupled
tasks: adaptive measurement planning and radio-field learning
from the acquired RSS data:
\begin{equation}
\begin{aligned}
\text{Planning:}\quad&
\max_{\Xi_{\mathrm{next}}}\;
G(\Xi_{\mathrm{next}};f_{\widehat{\theta}},\mathcal{D}_t),\\
\text{Learning:}\quad&
\min_{\theta}\;
\mathcal{L}\!\left(
\theta;\mathcal{D}_t
\cup\mathcal{D}(\Xi_{\mathrm{next}})
\right),\\
\text{subject to}\quad&
\Xi_{\mathrm{next}} \text{ starts at }x_t
\text{ and is collision-free},\\
&\operatorname{Length}(\Xi_{\mathrm{next}})
\leq L_{\mathrm{rem}}.
\end{aligned}
\label{eq:active_mapping_problem}
\end{equation}
Here, $G$ denotes the expected reconstruction benefit
of measurements along a candidate path, evaluated
using the latest available model $f_{\widehat{\theta}}$
and measurement history $\mathcal{D}_t$.
The parameters $\widehat{\theta}$ are obtained from
the most recently completed learning round and may
not yet incorporate all measurements in $\mathcal{D}_t$,
since acquisition can continue during model optimization. The dataset $\mathcal{D}(\Xi_{\mathrm{next}})$ contains
RSS measurements acquired along the selected path,
and $\mathcal{L}$ denotes the RSS fitting loss.
The remaining travel budget is
$L_{\mathrm{rem}}=L_{\max}-L_{\mathrm{used}}$,
where $L_{\mathrm{used}}$ is the distance already traveled.


\subsection{Gaussian Radio-Field Representation}

We instantiate $f_\theta$ using the 3D Gaussian Splatting-based
radio-field representation of
RadCloudSplat~\cite{wang2026radcloudsplat}, with
$\theta=\theta_{\mathrm{rad}}$.
The model represents virtual scatterers as anisotropic
3D Gaussians. Its trainable parameter set is
\begin{equation}
\theta_{\mathrm{rad}}
=
\left\{
\mathbf{T},\mathbf{B},\Phi_1,\Phi_2,\Phi_3,
\left\{
\tau_n^{\mathrm{rad}},
\Sigma_n^{\mathrm{rad}},
\phi_n^{\mathrm{rad}},
\varphi_n^{\mathrm{rad}}
\right\}_{n=1}^{N_g}
\right\},
\label{eq:radio_parameters}
\end{equation}
where $N_g$ is the number of Gaussians.
The parameters $\mathbf{T}$ and $\mathbf{B}$
reparameterize scatterer positions.
The network parameters $\Phi_1$ model attenuation magnitude,
while $\Phi_2$ and $\Phi_3$ map the scatterers to the
measurement domain by predicting the projected Gaussian
means and precision matrices, respectively.

For each scatterer, $\Sigma_n^{\mathrm{rad}}$ determines
its anisotropic spatial shape and orientation.
The spherical harmonic coefficients $\tau_n^{\mathrm{rad}}$
describe its direction-dependent radio response.
The parameters $\phi_n^{\mathrm{rad}}$ and
$\varphi_n^{\mathrm{rad}}$ describe the phase shift
in the complex attenuation and the signal phase
in the direction-dependent response, respectively.

The RSS prediction is
\begin{equation}
\widehat{r}_{\theta_{\mathrm{rad}}}(x)
=
f_{\theta_{\mathrm{rad}}}
(x;\mathcal{P},x_{\mathrm{BS}}).
\label{eq:radio_prediction}
\end{equation}
Here, $f_{\theta_{\mathrm{rad}}}$ follows the RSS
prediction in~\cite{wang2026radcloudsplat}, where
the projected Gaussian contributions are weighted by
attenuation and coherently combined to obtain received
signal power. The prediction is converted to the RSS
domain used for measurements, so predicted and measured
RSS have the same dimension and units.

\section{Methodology}
\label{sec:method}
\subsection{Framework Overview}

In this paper, we propose the EARMS framework to address the coupled planning and learning tasks defined in
(\ref{eq:active_mapping_problem}), as illustrated in Fig.~\ref{fig:pipeline}. EARMS  first collects an initial batch
of RSS measurements along a distance-driven path to train
the Gaussian radio-field model. The model then evaluates
candidate measurements using an approximate expected
information gain (EIG) criterion, while a local TSP planner
orders the selected locations according to travel distance. Newly acquired RSS measurements are queued
for incremental model updates with historical replay, allowing the refined model to inform
subsequent acquisition.
To avoid waiting for slower model training,
the planner continues acquisition using the latest
published model, while planning uncertainty is updated
between model publications and recalibrated after
each update.

\subsection{EIG-Based Active Planning}
\label{sec:active_planning}

The {\em Planning task} in ~\eqref{eq:active_mapping_problem}
seeks a feasible path whose measurements improve the
radio-field model. Since RSS at unvisited locations is
unknown, the reconstruction benefit $G$ cannot be evaluated
directly. We therefore use an approximate expected
information gain (EIG) criterion to score candidate
measurements, followed by local path planning through
the selected locations.

\begin{figure}[htbp]
\centering
\includegraphics[width=0.4\textwidth]{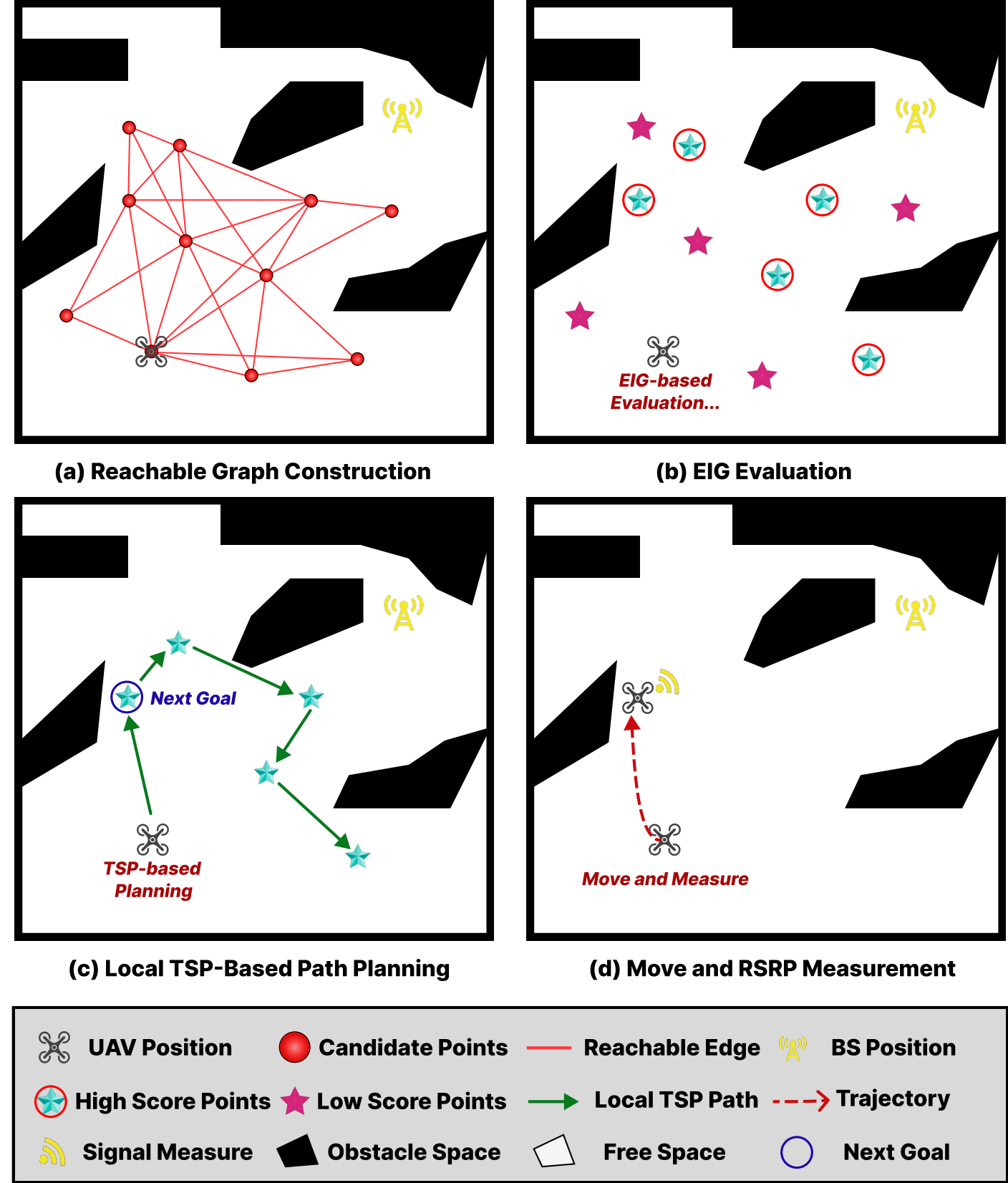}
\caption{EIG-based active planning:
(a) reachable graph construction;
(b) candidate measurement evaluation;
(c) location selection and path planning;
(d) robot motion and RSS collection.
Planning uncertainty is maintained by the asynchronous
coordination mechanism.}
\label{fig:eigplanning}
\end{figure}

\subsubsection{Candidate measurement evaluation} 
We evaluate candidate RSS measurements by estimating
their expected reduction in model parameter uncertainty.
For a candidate location $x$, EIG is defined as
\begin{equation}
\begin{aligned}
\operatorname{EIG}_t(x)
&= I(z_x;\theta_{\mathrm{EIG}}\mid\mathcal{D}_t)\\
&= H(\theta_{\mathrm{EIG}}\mid\mathcal{D}_t)
-
\mathbb{E}_{z_x\mid\mathcal{D}_t}
\left[
H(\theta_{\mathrm{EIG}}\mid\mathcal{D}_t,z_x)
\right],
\end{aligned}
\label{eq:eig_definition}
\end{equation}
where $z_x$ denotes the prospective RSS measurement
and $H$ denotes differential entropy.
The parameter subset $\theta_{\mathrm{EIG}}$ contains
the radio-response and attenuation parameters used
for information evaluation:
\begin{equation}
\theta_{\mathrm{EIG}}
=
\left\{
\tau_n^{\mathrm{rad}},
\phi_n^{\mathrm{rad}},
\varphi_n^{\mathrm{rad}}
\right\}_{n=1}^{N_g}
\cup\{\Phi_1\},
\label{eq:eig_parameters}
\end{equation}
Restricting uncertainty evaluation to this subset reduces
computational cost by treating geometric and projection
parameters as fixed, although the complete parameter set
$\theta$ remains trainable during model learning.
EIG serves as a surrogate for reconstruction benefit
rather than a direct measure of prediction-error reduction.

For the nonlinear radio-field model, we approximate EIG
using a local linearization around the latest learned
parameters $\widehat{\theta}$. With Gaussian parameter
uncertainty and independent Gaussian RSS noise of equal
variance across measurement channels, the local
information gain can be approximated by
\begin{equation}
\operatorname{EIG}_t(x)
\approx
\frac{1}{2}
\log\det\left(
I+
\frac{J_x C_t J_x^{\mathsf T}}{\sigma_z^2}
\right),
\label{eq:gaussian_eig}
\end{equation}
where $C_t$ is the current diagonal parameter covariance
at planning step $t$, $\sigma_z^2$ is the noise
variance per RSS channel, and $J_x$ is the prediction
Jacobian evaluated using the latest published model:
\begin{equation}
J_x
=
\left.
\frac{
\partial f_\theta(x;\mathcal{P},x_{\mathrm{BS}})
}{
\partial\theta_{\mathrm{EIG}}
}
\right|_{\theta=\widehat{\theta}}.
\label{eq:observation_jacobian}
\end{equation}
The Jacobian
$J_x\in\mathbb{R}^{N_b\times d}$,
where $d$ is the number of parameters in
$\theta_{\mathrm{EIG}}$,
maps parameter variations to changes in predicted RSS. At a fixed candidate location, $J_x$ changes when
a new model is published, whereas $C_t$ is maintained
as planning proceeds between model publications.

 For efficient evaluation, we use a trace-based
surrogate for the local Gaussian information gain.
With $s_t=\operatorname{diag}(C_t)$, define
\begin{equation}
a_x
=
\frac{1}{\sigma_z^2}
\operatorname{diag}(J_x^{\mathsf T}J_x).
\label{eq:candidate_information}
\end{equation}
Since $C_t$ is diagonal, the EIG score can be approximated by 
\begin{equation}
\operatorname{EIG}_t(x)
\approx
\frac{1}{2}\log\left(1+s_t^{\mathsf T}a_x\right).
\label{eq:diagonal_eig}
\end{equation}
This score is a lower-bound surrogate for
Eq.~\eqref{eq:gaussian_eig}, coinciding with it
for a single RSS channel.
It favors measurements sensitive to uncertain
parameter directions without requiring RSS values
from unvisited locations.


\subsubsection{Location Selection and Path Planning}

We approximately address the planning task in
Eq.~\eqref{eq:active_mapping_problem} through
EIG-based location selection followed by
travel-efficient ordering.

The planner uses a reachable graph $\mathcal{G}$ derived
from the point-cloud map, with collision-free connections
between candidate locations. For the first
stage, the planner evaluates the $K_{\mathrm{near}}$
nearest unvisited candidates and retains the
$K_{\mathrm{top}}$ locations with the largest EIG scores in Eq.~\eqref{eq:diagonal_eig}.
For the second stage, a local TSP solver orders the
selected locations using shortest-path distances
on $\mathcal{G}$.

The first location in the resulting order is selected
as the next target. After reaching the target and collecting RSS, the robot replans
using the latest available model and planning uncertainty. This
iterative process generates the executed path $\Xi$ and supplies
new RSS measurements for the learning task in
\eqref{eq:active_mapping_problem}. The complete EIG-based planning
pipeline is illustrated in Fig.~\ref{fig:eigplanning}.

\subsection{Online Gaussian Radio-Field Learning}
\label{sec:online_learning}

In the {\em Learning task} of 
~\eqref{eq:active_mapping_problem}, sequential, spatially uneven
RSS measurements are processed, with new observations often concentrated
in recently visited regions.
Training only on these observations can weaken the model's
fit to previously measured regions, whereas repeatedly
using the entire accumulated dataset increases training
cost as the mission proceeds.
We therefore combine newly acquired measurements with
historical replay for incremental model learning.

Specifically, the replay buffer $\mathcal{B}$ is initialized with
the measurements used for initial model training.
For each batch $\mathcal{D}_{\mathrm{new}}$ of
$N_{\mathrm{new}}$ observations, we sample
$N_{\mathrm{replay}}$ historical observations from
$\mathcal{B}$ to form $\mathcal{D}_{\mathrm{replay}}$.
We then address the learning task in
Eq.~\eqref{eq:active_mapping_problem} using
\begin{equation}
\mathcal{D}_{\mathrm{train}}
=
\mathcal{D}_{\mathrm{new}}
\cup
\mathcal{D}_{\mathrm{replay}}.
\label{eq:online_training_data}
\end{equation}
Starting from $\widehat{\theta}$, we minimize
$\mathcal{L}(\theta;\mathcal{D}_{\mathrm{train}})$
over all parameters in
Eq.~\eqref{eq:radio_parameters}.
After optimization, $\mathcal{D}_{\mathrm{new}}$
is added to $\mathcal{B}$ for subsequent replay.
To moderate parameter updates as learning proceeds,
we decay the learning rate after each round:
\begin{equation}
\eta_{\nu+1}
=
\gamma\eta_\nu,
\qquad 0<\gamma<1,
\label{eq:learning_rate_decay}
\end{equation}
where $\nu$ indexes learning rounds and $\gamma$
is the decay factor.

\subsection{Asynchronous Coordination}
\label{sec:async_coordination}

The planning and learning tasks in
Eq.~\eqref{eq:active_mapping_problem} operate at
different time scales.
Planning requires frequent target selection,
whereas learning takes longer to complete iterative
optimization.
 EARMS executes planning and learning asynchronously where
the high-frequency planner continues acquisition using
the latest published model, while the low-frequency
trainer optimizes the model using queued RSS batches.

 In EARMS, the EIG score combines shared parameter variance $s_t$
with candidate-specific information $a_x$.
While $a_x$ is evaluated using the latest published model,
$s_t$ must track acquisition progress between model updates.
We maintain this variance in the following two stages:

\subsubsection{Updates between model publications}
The initial variance is constructed from the measurements
collected for initial model training.
While the published model remains fixed, the planner
computes candidate contributions $a_x$ using
Eq.~\eqref{eq:candidate_information}.
After selecting a target $x^\star$, it immediately
updates the shared variance:
\begin{equation}
s_t
\leftarrow
\left(s_t^{-1}+a_{x^\star}\right)^{-1},
\label{eq:fantasy_update}
\end{equation}
where all inversions are element-wise.
This {\em expected-information update} update accounts for the
target's expected information without requiring its
RSS value or waiting for model optimization.
Subsequent EIG scores therefore reflect the information
expected from already selected locations, reducing
redundant acquisition.
The selected location remains pending until its
measurement is assimilated into a published model.

\subsubsection{Recalibration after model publication}
A model update changes prediction sensitivities,
so the variance accumulated under the previous model
must be recalculated.
When $\widehat{\theta}^{(\nu)}$ is published,
the planner removes the measurements used in that
learning round from the pending set.
It uses the initial measurement locations as a fixed
calibration set $\mathcal{X}_{\mathrm{cal}}$ and
reconstructs the shared variance:
\begin{equation}
s^{(\nu)}
=
\left[
\varepsilon\mathbf{1}
+
\sum_{x\in\mathcal{X}_{\mathrm{cal}}}
a_x\!\left(\widehat{\theta}^{(\nu)}\right)
+
\sum_{x\in\mathcal{X}_{\mathrm{pending}}^{(\nu)}}
a_x\!\left(\widehat{\theta}^{(\nu)}\right)
\right]^{-1},
\label{eq:posterior_rebase}
\end{equation}
where $\nu$ indexes completed learning rounds,
$\varepsilon>0$ provides regularization, and
$\mathcal{X}_{\mathrm{pending}}^{(\nu)}$ contains
selected locations not yet assimilated into the model. The
calibration and pending sets are disjoint to avoid double counting.

Upon model publication, the planner replaces its
current variance by setting $s_t\leftarrow s^{(\nu)}$.
For subsequent target selection, candidate contributions
$a_x$ are computed using $\widehat{\theta}^{(\nu)}$
and combined with this updated variance.
Algorithm~\ref{alg:earms} summarizes the concurrent
planning and learning procedures.

\begin{algorithm}[t]
\caption{Asynchronous Active Radio Mapping}
\label{alg:earms}
\KwIn{$\mathcal{P},x_{\mathrm{BS}},x_0,L_{\max}$}
\KwOut{$f_{\widehat{\theta}},\Xi$}

Build $\mathcal{G}$ and collect $(\mathcal{D}_0,\Xi,x_t)$\;
Train $\widehat{\theta}^{(0)}$ on $\mathcal{D}_0$\;
$\widehat{\theta}\gets\widehat{\theta}^{(0)},\
 \mathcal{B}\gets\mathcal{D}_0,\
 \mathcal{Q},\mathcal{X}_{\mathrm{pending}}\gets\emptyset$\;
$\mathcal{X}_{\mathrm{cal}}\gets\operatorname{Locations}(\mathcal{D}_0)$\;
$s_t\gets s^{(0)}$ via \eqref{eq:posterior_rebase}\;
$L_{\mathrm{rem}}\gets L_{\max}-\operatorname{Length}(\Xi)$\;

\tcp{Concurrent planner and trainer}
\While{acquisition active}{
    \If{new publication $(\widehat{\theta}^{(\nu)},\mathcal{X}_{\mathrm{used}})$}{
        $\mathcal{X}_{\mathrm{pending}}\gets
         \mathcal{X}_{\mathrm{pending}}\setminus\mathcal{X}_{\mathrm{used}}$\;
        $(\widehat{\theta},s_t)\gets(\widehat{\theta}^{(\nu)},s^{(\nu)})$
        via \eqref{eq:posterior_rebase}\;
    }
    $\mathcal{C}_{\mathrm{near}}\gets
     \operatorname{Nearest}_{K_{\mathrm{near}}}
     \{x\in\mathcal{V}_{\mathrm{unvisited}}:
     d_{\mathcal{G}}(x_t,x)\le L_{\mathrm{rem}}\}$\;
    \lIf{$\mathcal{C}_{\mathrm{near}}=\emptyset$}
        {Stop acquisition and \textbf{break}}
    $\mathcal{C}_{\mathrm{top}}\gets
     \operatorname{Top}_{K_{\mathrm{top}}}
     (\mathcal{C}_{\mathrm{near}},\mathrm{EIG}_t)$
     via \eqref{eq:diagonal_eig}\;
    $x^\star\gets
     \operatorname{FirstTSP}(x_t,\mathcal{C}_{\mathrm{top}})$\;
    $s_t\gets(s_t^{-1}+a_{x^\star})^{-1},\
     \mathcal{X}_{\mathrm{pending}}\gets
     \mathcal{X}_{\mathrm{pending}}\cup\{x^\star\}$\;
    Execute $\xi$ to $x^\star$, mark visited, and enqueue RSS\;
    $\Xi\gets\Xi\oplus\xi,\quad
     x_t\gets x^\star,\quad
     L_{\mathrm{rem}}\gets L_{\mathrm{rem}}-\operatorname{Length}(\xi)$\;
}

\While{acquisition active or $\mathcal{Q}\neq\emptyset$}{
    Read $\mathcal{D}_{\mathrm{new}}$ from $\mathcal{Q}$ and
    sample $\mathcal{D}_{\mathrm{replay}}$ from $\mathcal{B}$\;
    $\widehat{\theta}^{(\nu+1)}\gets
      \operatorname{Train}\bigl(\widehat{\theta}^{(\nu)},
      \mathcal{D}_{\mathrm{new}}\cup\mathcal{D}_{\mathrm{replay}}\bigr)$\;
    $\mathcal{B}\gets\mathcal{B}\cup\mathcal{D}_{\mathrm{new}},\
     \eta\gets\gamma\eta$\;
    Publish $(\widehat{\theta}^{(\nu+1)},
      \operatorname{Locations}(\mathcal{D}_{\mathrm{new}}))$\;
    Release $\mathcal{D}_{\mathrm{new}}$ from $\mathcal{Q}$ and
    set $\nu\gets\nu+1$\;
}
\end{algorithm}

\section{EXPERIMENTS}

\subsection{Implementation Details}
\label{sec:training_details}

The robot collects $n_{\mathrm{init}}=100$ measurements
using distance-driven sampling.
The initial path counts toward the travel budget,
and all methods share the same initial data and model
within each trial.
These measurement locations form the fixed calibration
set $\mathcal{X}_{\mathrm{cal}}$.
Planning uses $K_{\mathrm{near}}=30$,
$K_{\mathrm{top}}=10$, $\sigma_z^2=1$,
and $\varepsilon=10^{-2}$.

The radio field uses $N_g=1000$ Gaussians in City
and $N_g=512$ in the other scenes, initialized at
the $N_g$ point-cloud locations nearest to the BS.
Training minimizes the MSE loss of the measured RSS and the predicted RSS
using Adam with $(\beta_1,\beta_2)=(0.9,0.999)$
and no weight decay.
Initial training and each online update use
2,000 iterations with a batch size of 256.
Each update combines $N_{\mathrm{new}}=50$ new
measurements with $N_{\mathrm{replay}}=500$ historical
samples drawn uniformly with replacement.

Initial learning rates are $2.5\times10^{-3}$ and
$1.25\times10^{-4}$ for DC and higher-order
spherical harmonic coefficients,
$5\times10^{-2}$ for opacity,
$5\times10^{-3}$ for scaling,
$10^{-2}$ for $\mathbf{T}$ and $\mathbf{B}$,
and $10^{-3}$ for rotations, networks, and phases.
All learning rates decay by $\gamma=0.985$
after each online update.


\subsection{Benchmark Comparison}
\begin{figure}[htbp]
\centering
\includegraphics[width=0.4\textwidth]{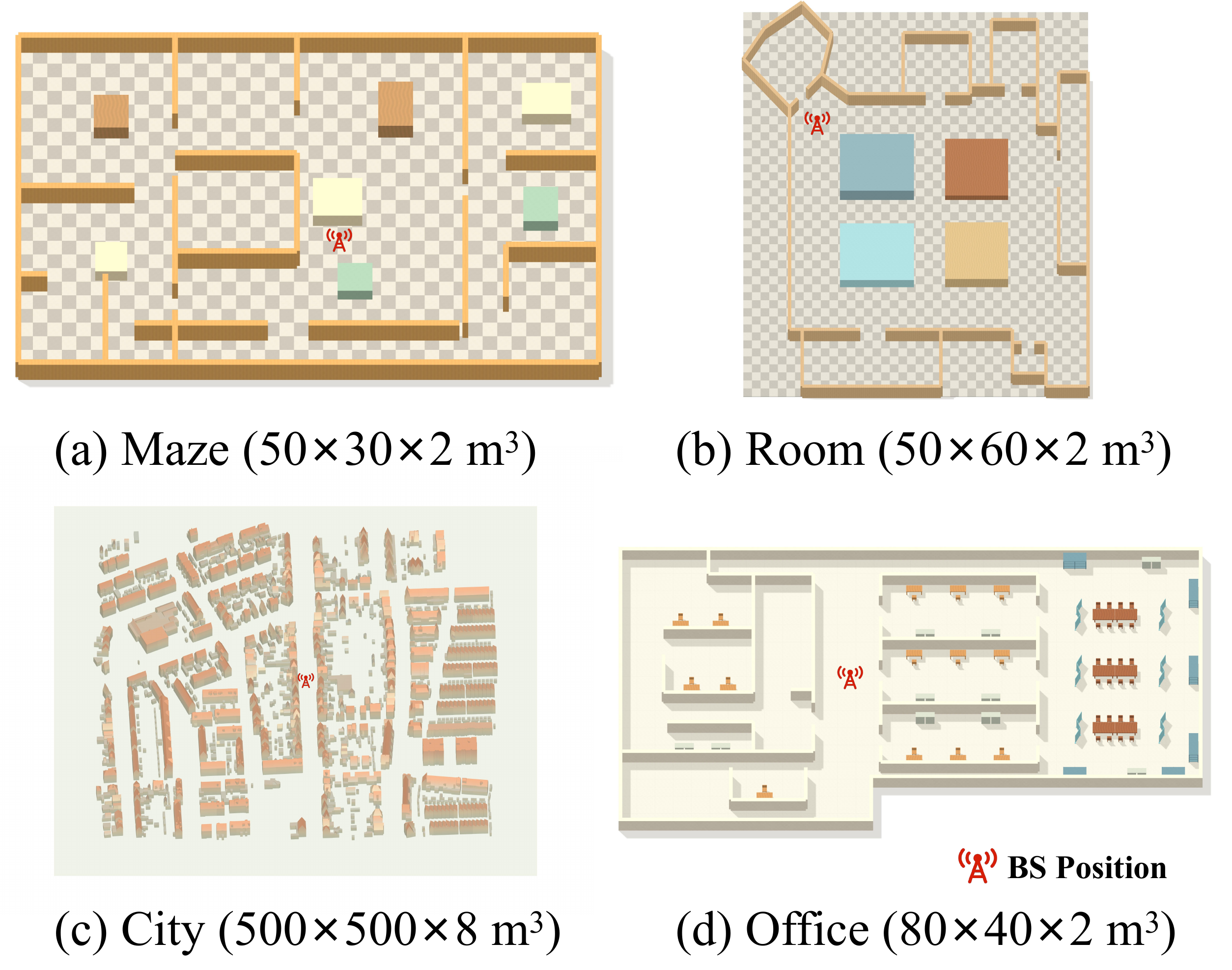} 
\caption{The simulation experiment scenarios.}
\label{fig:scene}
\end{figure}

\noindent\textbf{1) Experimental setup:}
All experiments are conducted on a single NVIDIA RTX 5060 GPU. We use four Sionna RT simulation
scenarios~\cite{hoydis2023sionna} with different geometric structures and occlusion patterns, as shown in Fig.~\ref{fig:scene}. The carrier frequency is $3.5$ GHz, and the transmit power is $30$ dBm. The base station uses eight beams arranged in a $4\times2$ grid, and the maximum
propagation path depth is set to $8$.

Eight-beam radio measurements are generated on a horizontal
plane at a height of $1.5$ m, with sampling resolutions of
$1$ m for Maze, Room, and Office, and $10$ m for City.
The reachable graph is constructed from the point-cloud-derived
occupancy map using grid-based ray tracing to identify
collision-free connections between candidate locations. 

\noindent\textbf{2) Radio-field representation comparison:}
To justify the choice of representation, we train each
model offline using the first $25\%$, $50\%$, $75\%$,
and $100\%$ of the measurements selected uniformly at random. Each model is trained to full convergence without imposing a limit on the number of training iterations.
All methods use identical training subsets and the same
full-map evaluation set, using the mean absolute error (MAE):
\begin{equation}
\operatorname{MAE}
=
\frac{1}{|\mathcal{L}_{o}|}
\sum_{l\in\mathcal{L}_{o}}
\left|
\hat{y}_{l}-y_{l}^{\mathrm{GT}}
\right|,
\label{eq:mae}
\end{equation}
where $\mathcal{L}_{o}$ denotes the full-map evaluation
locations, and
$\hat{y}_{l}$ and $y_{l}^{\mathrm{GT}}$ denote the predicted and ground
truth signal strengths at location $l$, respectively. At the $100\%$ ratio, all evaluation locations are included in training; this setting therefore measures full-map fitting rather than held-out prediction.

\begin{table}[htbp]
\centering
\fontsize{4pt}{5pt}\selectfont
\setlength{\tabcolsep}{3pt}
\renewcommand{\arraystretch}{0.85}

\caption{MAE of Predicted Signal Strength (dB)}
\label{tab:mae_input_ratio}

\resizebox{0.8\columnwidth}{!}{%
\begin{tabular}{c c c c c c}
\toprule

\multirow{2}{*}{\textbf{Scene}}
&
\multirow{2}{*}{\textbf{Method}}
&
\multicolumn{4}{c}{\textbf{Training Dataset Percentage}} \\

\cmidrule(lr){3-6}

&
&
\textbf{25\%}
&
\textbf{50\%}
&
\textbf{75\%}
&
\textbf{100\%}
\\

\midrule

\multirow{4}{*}{\shortstack{\textbf{Maze}}}

& Kriging~\cite{sato2020radio}
& 12.17
& 11.83
& 10.92
& 9.81
\\

& NeRF2~\cite{zhao2023nerf2}
& 7.19
& 6.90
& 6.58
& 5.27
\\

& FERMI~\cite{luo2025fermi}
& 6.81
& 6.32
& 5.94
& 4.68
\\

& Ours
& \textbf{4.91}
& \textbf{4.66}
& \textbf{4.30}
& \textbf{2.92}
\\

\midrule

\multirow{4}{*}{\shortstack{\textbf{Room}}}

& Kriging~\cite{sato2020radio}
& 10.83
& 9.37
& 8.50
& 7.88
\\

& NeRF2~\cite{zhao2023nerf2}
& 6.87
& 5.58
& 5.44
& 4.41
\\

& FERMI~\cite{luo2025fermi}
& 5.03
& 4.89
& 4.27
& 3.31
\\

& Ours
& \textbf{3.35}
& \textbf{3.04}
& \textbf{2.97}
& \textbf{1.68}
\\
\midrule

\multirow{4}{*}{\shortstack{\textbf{City}}}

& Kriging~\cite{sato2020radio}
& 13.41
& 11.85
& 10.37
& 8.82
\\

& NeRF2~\cite{zhao2023nerf2}
& 7.39
& 6.83
& 5.71
& 4.71
\\

& FERMI~\cite{luo2025fermi}
& 6.00
& 5.87
& 5.24
& 4.52
\\

& Ours
& \textbf{4.98}
& \textbf{4.69}
& \textbf{3.84}
& \textbf{3.08}
\\

\midrule

\multirow{4}{*}{\shortstack{\textbf{Office}}}

& Kriging~\cite{sato2020radio}
& 11.53
& 9.77
& 7.98
& 7.22
\\

& NeRF2~\cite{zhao2023nerf2}
& 5.79
& 5.61
& 4.79
& 4.15
\\

& FERMI~\cite{luo2025fermi}
& 4.86
& 4.49
& 4.18
& 3.35
\\

& Ours
& \textbf{3.85}
& \textbf{3.19}
& \textbf{2.99}
& \textbf{1.80}
\\

\bottomrule
\end{tabular}%
}
\end{table}

Table~\ref{tab:mae_input_ratio} reports the full-map MAE.
The adopted RadCloudSplat representation~\cite{wang2026radcloudsplat} achieves the lowest error across all four scenes and data ratios, supporting its use as our reconstruction backbone.



\noindent\textbf{3) Active radio mapping comparison:}

We compare active sampling strategies under limited path
budgets. All settings are identical across methods except
for measurement selection and routing:
\begin{itemize}
    \item \textbf{Random}: randomly selects an unvisited location;
    \item \textbf{Boundary}: selects the reachable location farthest from
    the sampled region to expand coverage;
    \item \textbf{Nearest}: selects the reachable candidate closest to the
    current position;
    \item \textbf{Fisher/cost}: greedily selects the next measurement location with the highest gain, defined as the EIG score divided by the travel cost from the current position.
\end{itemize}

\begin{figure}[htbp]
\centering
\includegraphics[width=0.45\textwidth]{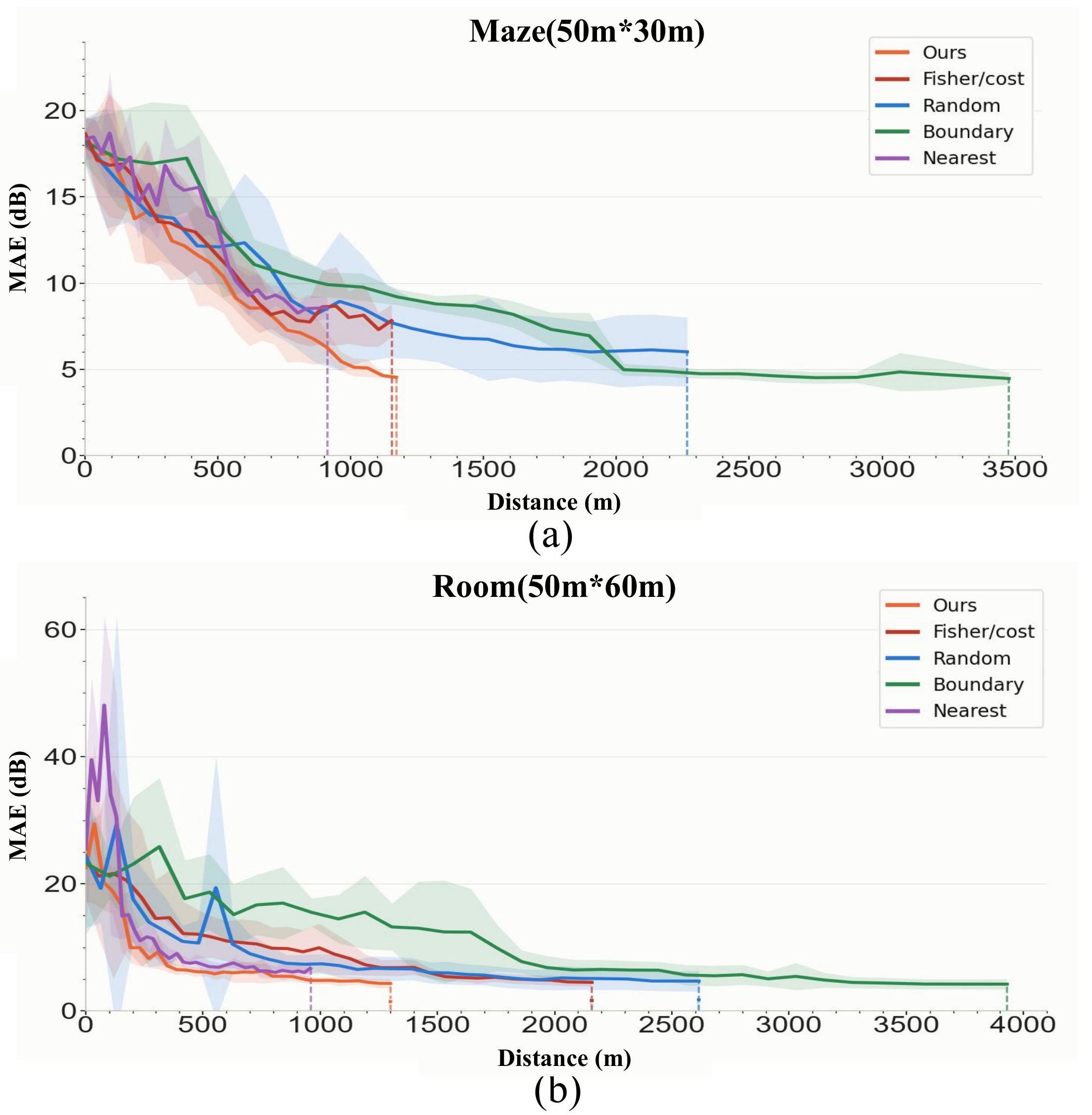} 
\caption{The MAE curves over the complete sampling process.}
\label{fig:compare}
\end{figure}

We evaluate MAE at cumulative path budgets of $50\%$, $70\%$, and
$90\%$, where the full budget is defined as the total path length
required by Nearest to visit all sampling locations. Training stability
is assessed using the mean error increase, $\mathrm{MEI}_{\mathrm{full}}$, computed over the entire sampling process:
\begin{equation}
\mathrm{MEI}_{\mathrm{full}}
=
\frac{1}{T-1}
\sum_{k=2}^{T}
\max(e_k-e_{k-1},0).
\label{eq:mei}
\end{equation}

\begin{table}[htbp]
\centering
\caption{Comparison of reconstruction accuracy and training stability.}
\label{tab:active_sampling_comparison}
\scriptsize
\setlength{\tabcolsep}{3pt}
\renewcommand{\arraystretch}{1.0}

\begin{tabular*}{\columnwidth}{@{\extracolsep{\fill}}clcccc@{}}
\toprule
\multirow{2}{*}{\textbf{Scene}}
& \multirow{2}{*}{\textbf{Method}}
& $\mathbf{MAE}_{50\%}$
& $\mathbf{MAE}_{70\%}$
& $\mathbf{MAE}_{90\%}$
& $\mathbf{MEI}_{\mathrm{full}}$ \\
& & (dB) & (dB) & (dB) & \\
\midrule

\multirow{5}{*}{\shortstack{\textbf{Maze}\\$50 \times 30$}}
& Random      & 12.18 & 11.82 & 9.26 & 0.42 \\
& Boundary    & 14.97 & 11.08 & 10.73 & 0.47 \\
& Nearest     & 14.33 & 9.49  & 9.08 & 0.88 \\
& Fisher/cost & 12.31 & 9.03  & 8.12 & 0.36 \\
& Ours & \textbf{9.27} & \textbf{7.61}
       & \textbf{7.12} & \textbf{0.21} \\
\midrule

\multirow{5}{*}{\shortstack{\textbf{Room}\\$50 \times 60$}}
& Random      & 14.72 & 9.73  & 7.98  & 1.05 \\
& Boundary    & 18.20 & 15.76 & 14.37 & 1.83 \\
& Nearest     & 7.55  & 6.95  & 6.72  & 2.58 \\
& Fisher/cost & 12.01 & 11.78 & 10.83  & 0.85 \\
& Ours & \textbf{6.08} & \textbf{5.71}
       & \textbf{5.01} & \textbf{0.62} \\
\midrule

\multirow{5}{*}{\shortstack{\textbf{City}\\$500 \times 500$}}
& Random      & 15.24 & 12.36 & 10.36  & 0.73 \\
& Boundary    & 19.47 & 16.82 & 15.24 & 1.02 \\
& Nearest     & 9.86  & \textbf{7.18} & 6.83 & 0.44 \\
& Fisher/cost & 11.72 & 8.24  & 6.52  & 0.57 \\
& Ours & \textbf{8.01} & 7.47
       & \textbf{5.26} & \textbf{0.33} \\
\midrule

\multirow{5}{*}{\shortstack{\textbf{Office}\\$80 \times 40$}}
& Random      & 11.86 & 9.18  & 8.94  & 1.78 \\
& Boundary    & 16.43 & 13.92 & 12.94 & 1.46 \\
& Nearest     & 10.24 & 8.48  & 6.35  & 1.19 \\
& Fisher/cost & 9.94  & 8.72  & 8.23  & 0.45 \\
& Ours & \textbf{5.32} & \textbf{4.34}
       & \textbf{4.01} & \textbf{0.18} \\
\bottomrule
\end{tabular*}
\end{table}

Each strategy is run independently 10
times in each scenario with randomized training seeds. Table~\ref{tab:active_sampling_comparison}
presents the experimental results, and Fig.~\ref{fig:compare} shows the
MAE curves over the complete sampling process. Overall, the proposed
active planning strategy achieves lower reconstruction error at most budget checkpoints and lower MEI across all scenes.

\subsection{Ablation Study}

To evaluate individual planning components, we compare
the following variants in Maze and Room using 10 random
seeds per scene, with results averaged over all 20 runs:

\begin{table}[htbp]
\centering
\scriptsize
\setlength{\tabcolsep}{3pt}
\renewcommand{\arraystretch}{1.0}

\caption{Ablation study of planning components}
\label{tab:ablation}

\resizebox{0.8\columnwidth}{!}{%
\begin{tabular}{c c c c c}
\toprule

\textbf{Method}
&
\textbf{MAE$_{50\%}$}
&
\textbf{MAE$_{70\%}$}
&
\textbf{MAE$_{90\%}$}
&
\textbf{MEI$_{\mathrm{full}}$}
\\

\textbf{}
&
\textbf{(dB)}
&
\textbf{(dB)}
&
\textbf{(dB)}
&
\\

\midrule

w/o EIG
& 11.51
& 9.89
& 8.72
& 1.48

\\

w/o TSP
& 11.58
& 10.11
& 9.24
& 1.07

\\

w/o UU
& 10.31
& 8.12
& 7.52
& 0.63

\\

Ours
& \textbf{7.68}
& \textbf{6.66}
& \textbf{6.07}
& \textbf{0.42}
\\

\bottomrule
\end{tabular}%
}
\end{table}

\begin{itemize}
    \item \textbf{w/o EIG}: removes EIG-based candidate scoring and randomly selects $K_{\mathrm{top}}$ locations;
    \item \textbf{w/o TSP}: removes local TSP planning and greedily
    selects the candidate with the highest EIG;
    \item \textbf{w/o UU}: removes both expected-information update and recalibration after model publication.
\end{itemize}
Table~\ref{tab:ablation} summarizes the MAE at different budgets and
$\mathrm{MEI}_{\mathrm{full}}$ over the complete training process. Removing any planning component degrades reconstruction accuracy or stability, while the complete method achieves the best overall performance.

We further analyze the effects of replay and learning-rate decay on
online training by comparing the following two variants:
\begin{itemize}
    \item \textbf{w/o Replay}: fine-tunes the model using only newly collected data, without replay;
    \item \textbf{w/o LR Decay}: removes learning-rate decay.
\end{itemize}

\begin{table}[htbp]
\centering
\scriptsize
\setlength{\tabcolsep}{3.2pt}
\renewcommand{\arraystretch}{1.05}

\caption{Ablation study of online training components}
\label{tab:training_ablation}

\resizebox{\columnwidth}{!}{%
\begin{tabular}{lccccc}
\toprule
\textbf{Variant}
&
\textbf{MAE$_{50\%}$ }
&
\textbf{MAE$_{70\%}$}
&
\textbf{MAE$_{90\%}$}
&
\textbf{MEI$_{\mathrm{full}}$}
&
\textbf{Batch Train Time}
\\

\textbf{}
&
\textbf{(dB)}
&
\textbf{(dB)}
&
\textbf{(dB)}
&
&
\textbf{(s)}
\\

\midrule

w/o Replay
& 14.27
& 12.81
& 11.03
& 2.80
& 26.63
\\

w/o LR Decay
& 8.06
& 7.11
& 6.92
& 1.36
& 29.64
\\

Ours
& \textbf{7.68}
& \textbf{6.66}
& \textbf{6.07}
& \textbf{0.42}
& \textbf{29.70}
\\

\bottomrule
\end{tabular}%
}
\end{table}

Table~\ref{tab:training_ablation} compares the MAE,
$\mathrm{MEI}_{\mathrm{full}}$, and training time per batch for the
different settings. Removing replay slightly reduces training time but
substantially increases reconstruction error. Removing learning-rate
decay increases $\mathrm{MEI}_{\mathrm{full}}$, indicating that
round-wise learning-rate decay reduces fluctuations in later training
and improves overall stability.

\begin{figure}[htbp]
\centering
\includegraphics[width=0.38\textwidth]{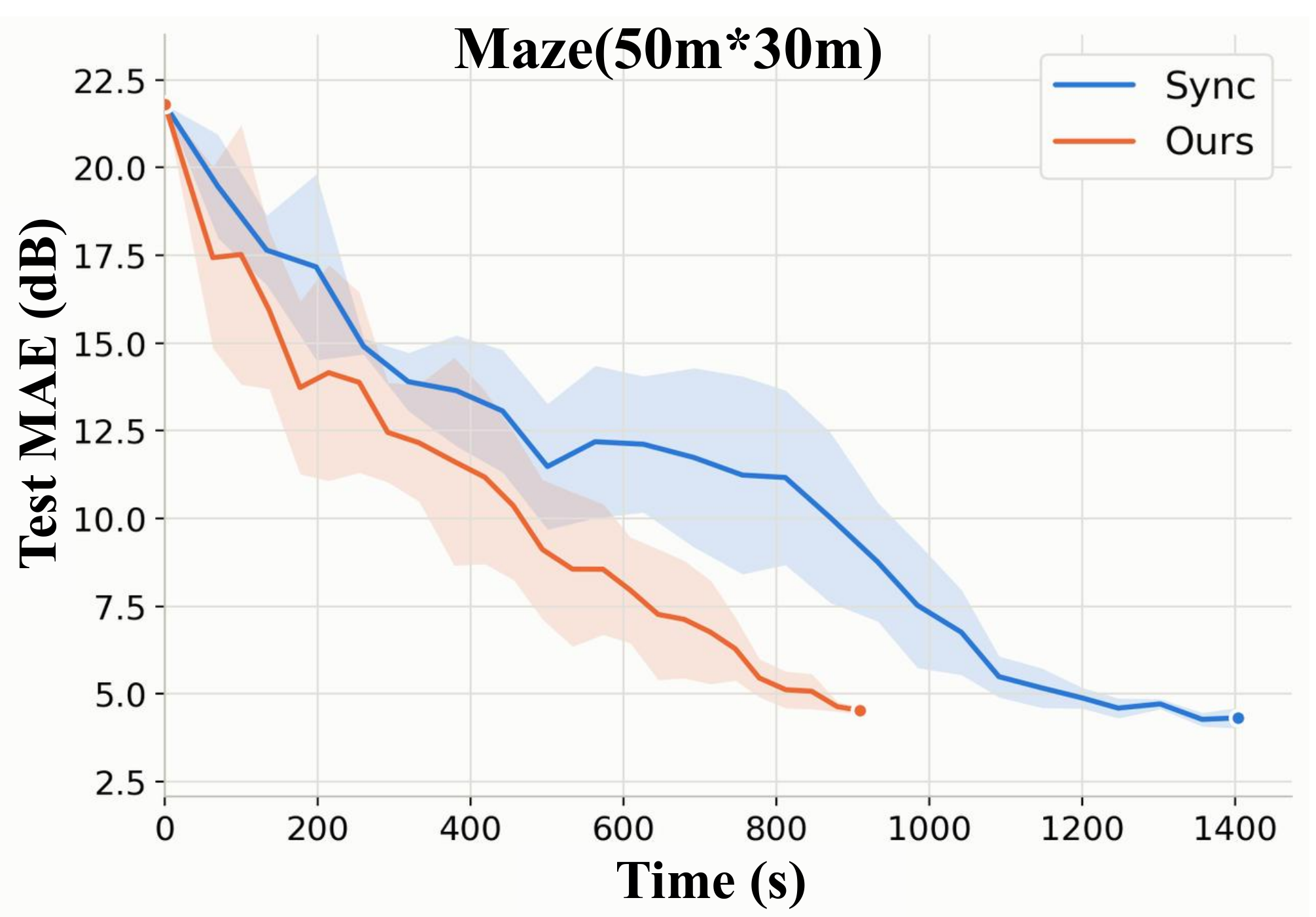} 
\caption{Comparison of synchronous and asynchronous frameworks.}
\label{fig:async_comparison}
\end{figure}

We compare EARMS with a synchronous variant (Sync) in Maze
over 10 random seeds, with both methods terminating at the same
path budget. Sync pauses planning and acquisition during model
updates. Fig.~\ref{fig:async_comparison} shows mean MAE with
shaded variance bands. Elapsed time includes initialization,
robot motion, planning, training, and model publication.
EARMS reaches comparable accuracy in less time through
concurrent planning and training.

\subsection{Real-World Experiments}

\begin{figure}[h]
\centering
\includegraphics[width=0.45\textwidth]{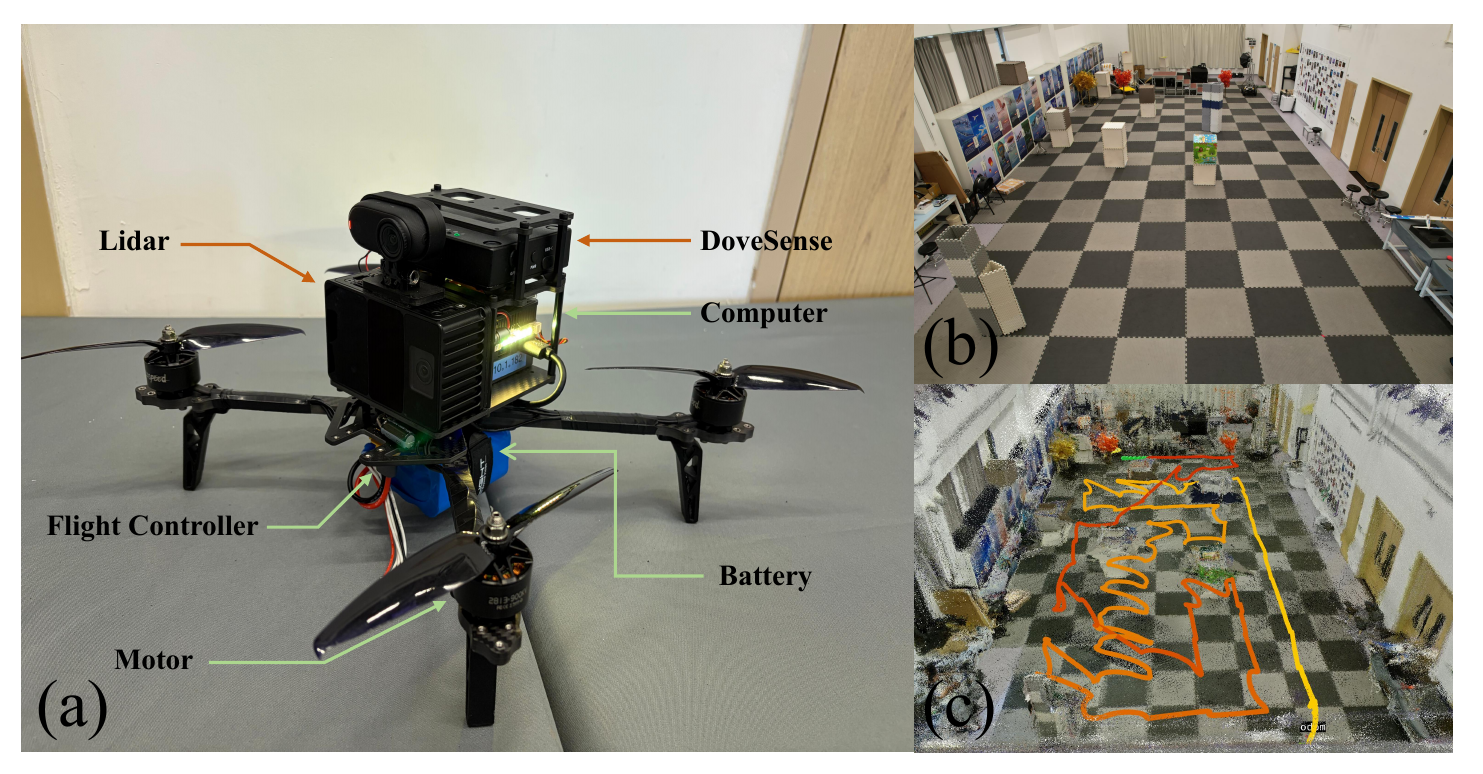} 
\caption{(a) UAV equipped with Lidar and an RSS measurement module; (b) experimental environment; (c) signal measurement path and point cloud.}
\label{fig:realexp}
\end{figure}

Finally, we evaluate EARMS in a $20\,\mathrm{m}\times6\,\mathrm{m}$ indoor
environment (Fig.~\ref{fig:realexp}), where a single-beam 5G
distributed-antenna base station is located outside the room,
creating an NLOS setting. The UAV uses a Manifold Odin1 for
localization and point-cloud acquisition, a DoveSense device for
RSS measurements, and an onboard Intel N150 for planning; model
training runs on an NVIDIA RTX 5060 GPU. It flies at up to
$1\,\mathrm{m/s}$, samples every $1\,\mathrm{m}$, and averages
RSS readings during a $1\,\mathrm{s}$ hover at each selected
location. The model is updated every five measurements. After traveling $32.6\,\mathrm{m}$ and sampling approximately 50\% of the area, EARMS reduces the full-map RSS prediction
MAE to $2\,\mathrm{dB}$, as shown in Fig.~\ref{fig:realworld}.
\section{CONCLUSIONS}



In this work, we propose EARMS, a 3DGS-based framework for active radio mapping. By integrating EIG-based active planning and asynchronous online training, EARMS enables continuous data acquisition and accurate reconstruction. Simulation and real-world experiments validate its effectiveness. Future work will focus on joint online estimation of environmental geometry and radio propagation in unknown environments.




\bibliographystyle{ieeetr}
\bibliography{ref}

@article{romero2022radio,
  title={Radio map estimation: A data-driven approach to spectrum cartography},
  author={Romero, Daniel and Kim, Seung-Jun},
  journal={IEEE Signal Processing Magazine},
  volume={39},
  number={6},
  pages={53--72},
  year={2022},
  publisher={IEEE}
}

@inproceedings{semkin2021lightweight,
  title={Lightweight {UAV}-based measurement system for air-to-ground channels at 28 {GHz}},
  author={Semkin, Vasilii and Kang, Seongjoon and Haarla, Jaakko and Xia, William and Huhtinen, Ismo and Geraci, Giovanni and Lozano, Angel and Loianno, Giuseppe and Mezzavilla, Marco and Rangan, Sundeep},
  booktitle={2021 IEEE 32nd Annual International Symposium on Personal, Indoor and Mobile Radio Communications (PIMRC)},
  pages={848--853},
  year={2021},
  organization={IEEE}
}

@ARTICLE{kuo2010discriminant,
  author={Kuo, Sheng-Po and Tseng, Yu-Chee},
  journal={IEEE Transactions on Mobile Computing}, 
  title={{Discriminant minimization search for large-scale RF-based localization systems}}, 
  year={2011},
  volume={10},
  number={2},
  pages={291-304},
  doi={10.1109/TMC.2010.67}}

@inproceedings{sato2020radio,
  title={Radio environment map construction with joint space-frequency interpolation},
  author={Sato, Koya and Inage, Kei and Fujii, Takeo},
  booktitle={2020 International Conference on Artificial Intelligence in Information and Communication (ICAIIC)},
  pages={051--054},
  year={2020},
  organization={IEEE}
}

@article{bi2019engineering,
  title={Engineering radio maps for wireless resource management},
  author={Bi, Suzhi and Lyu, Jiangbin and Ding, Zhi and Zhang, Rui},
  journal={IEEE Wireless Communications},
  volume={26},
  number={2},
  pages={133--141},
  year={2019},
  publisher={IEEE}
}

@article{mildenhall2021nerf,
  title={{NeRF}: Representing scenes as neural radiance fields for view synthesis},
  author={Mildenhall, Ben and Srinivasan, Pratul P and Tancik, Matthew and Barron, Jonathan T and Ramamoorthi, Ravi and Ng, Ren},
  journal={Communications of the ACM},
  volume={65},
  number={1},
  pages={99--106},
  year={2021},
  publisher={ACM, New York, NY, USA}
}

@article{kerbl20233d,
author = {Kerbl, Bernhard and Kopanas, Georgios and Leimkuehler, Thomas and Drettakis, George},
title = {{3D} {Gaussian} splatting for real-time radiance field rendering},
year = {2023},
issue_date = {August 2023},
publisher = {Association for Computing Machinery},
address = {New York, NY, USA},
volume = {42},
number = {4},
issn = {0730-0301},
url = {https://doi.org/10.1145/3592433},
doi = {10.1145/3592433},
journal = {ACM Trans. Graph.},
month = jul,
articleno = {139},
numpages = {14}
}

@inproceedings{wang2026radcloudsplat,
  title={{RadCloudSplat}: Scatterer-driven {3D} {Gaussian} splatting with point-cloud priors for radiomap extrapolation},
  author={Wang, Yiheng and Xue, Ye and Zhang, Shutao and Fan, Hongmiao and Chang, Tsung-Hui},
  booktitle={IEEE INFOCOM 2026-IEEE Conference on Computer Communications},
  pages={1--10},
  year={2026},
  organization={IEEE}
}

@article{xue2026point,
  title={Point-cloud-assistant localized statistical channel prediction by tangent {Gaussian} splatting},
  author={Xue, Ye and Wang, Yiheng and Shao, Xinhua and Yan, Qi and Zhang, Shutao and Chang, Tsung-Hui},
  journal={IEEE Transactions on Wireless Communications},
  volume={25},
  pages={17816--17830},
  year={2026},
  publisher={IEEE},
  doi={10.1109/TWC.2026.3696997},
  url={https://doi.org/10.1109/TWC.2026.3696997}
}

@article{polyzos2024bayesian,
  title={{Bayesian} active learning for sample efficient {5G} radio map reconstruction},
  author={Polyzos, Konstantinos D and Sadeghi, Alireza and Ye, Wei and Sleder, Steven and Houssou, Kodjo and Calder, Jeff and Zhang, Zhi-Li and Giannakis, Georgios B},
  journal={IEEE Transactions on Wireless Communications},
  volume={23},
  number={12},
  pages={19382--19396},
  year={2024},
  publisher={IEEE}
}

@article{popovic2020informative,
  title={An informative path planning framework for {UAV}-based terrain monitoring},
  author={Popovi{\'c}, Marija and Vidal-Calleja, Teresa and Hitz, Gregory and Chung, Jen Jen and Sa, Inkyu and Siegwart, Roland and Nieto, Juan},
  journal={Autonomous Robots},
  volume={44},
  number={6},
  pages={889--911},
  year={2020},
  publisher={Springer}
}

@inproceedings{jiang2023fisherrf,
  title={{FisherRF}: Active view selection and mapping with radiance fields using {Fisher} information},
  author={Jiang, Wen and Lei, Boshu and Daniilidis, Kostas},
  booktitle={European conference on computer vision},
  pages={422--440},
  year={2024},
  organization={Springer}
}

@inproceedings{jin2024gs,
  title={{GS-Planner}: A {Gaussian}-splatting-based planning framework for active high-fidelity reconstruction},
  author={Jin, Rui and Gao, Yuman and Wang, Yingjian and Wu, Yuze and Lu, Haojian and Xu, Chao and Gao, Fei},
  booktitle={2024 IEEE/RSJ International Conference on Intelligent Robots and Systems (IROS)},
  pages={11202--11209},
  year={2024},
  organization={IEEE}
}

@ARTICLE{shrestha2022spectrum,
  author={Shrestha, Raju and Romero, Daniel and Chepuri, Sundeep Prabhakar},
  journal={IEEE Transactions on Wireless Communications}, 
  title={{Spectrum Surveying: Active radio map estimation with autonomous UAVs}}, 
  year={2023},
  volume={22},
  number={1},
  pages={627-641},
  doi={10.1109/TWC.2022.3197087}}

@inproceedings{lu2025bayesian,
  title={{Bayesian}-driven graph reasoning for active radio map construction},
  author={Lu, Wenlihan and Gao, Shijian and Wen, Miaowen and Liang, Yuxuan and Yang, Liuqing and Chae, Chan-Byoung and Poor, H Vincent},
  booktitle={2025 Seventeenth International Conference on Wireless Communications and Signal Processing (WCSP)},
  pages={1--6},
  year={2025},
  organization={IEEE}
}

@inproceedings{xu2025hgs,
  title={{HGS-Planner}: Hierarchical planning framework for active scene reconstruction using {3D} {Gaussian} splatting},
  author={Xu, Zijun and Jin, Rui and Wu, Ke and Zhao, Yi and Zhang, Zhiwei and Zhao, Jieru and Gao, Fei and Gan, Zhongxue and Ding, Wenchao},
  booktitle={2025 IEEE International Conference on Robotics and Automation (ICRA)},
  pages={14161--14167},
  year={2025},
  organization={IEEE}
}

@inproceedings{wen2025wrf,
  title={{WRF-GS}: Wireless radiation field reconstruction with {3D} {Gaussian} splatting},
  author={Wen, Chaozheng and Tong, Jingwen and Hu, Yingdong and Lin, Zehong and Zhang, Jun},
  booktitle={IEEE INFOCOM 2025-IEEE Conference on Computer Communications},
  pages={1--10},
  year={2025},
  organization={IEEE}
}

@inproceedings{zhao2023nerf2,
  title={{NeRF2}: Neural radio-frequency radiance fields},
  author={Zhao, Xiaopeng and An, Zhenlin and Pan, Qingrui and Yang, Lei},
  booktitle={Proceedings of the 29th Annual International Conference on Mobile Computing and Networking},
  pages={1--15},
  year={2023}
}

@INPROCEEDINGS{luo2025fermi, 
    AUTHOR    = {Yiming Luo AND Yunfei Wang AND Hongming Chen AND Chengkai Wu AND Ximin Lyu AND Jinni Zhou AND Jun Ma AND Fu Zhang AND Boyu Zhou}, 
    TITLE     = {{FERMI}: Flexible radio mapping with a hybrid propagation model and scalable autonomous data collection}, 
    BOOKTITLE = {Proceedings of Robotics: Science and Systems}, 
    YEAR      = {2025}, 
    ADDRESS   = {Los Angeles, CA, USA}, 
    MONTH     = {June}, 
    DOI       = {10.15607/RSS.2025.XXI.095} 
}

@article{xue2026uncertainty,
  title={Uncertainty-driven {3D} {Gaussian} splatting active mapping via anisotropic visibility field},
  author={Xue, Shangjie and Dill, Jesse and Ahuja, Dhruv and Dellaert, Frank and Tsiotras, Panagiotis and Xu, Danfei},
  journal={arXiv preprint arXiv:2605.30342},
  year={2026}
}

@article{jia2026rendering,
  title={Rendering-aware {Bayesian} {3D} {Gaussian} splatting with native uncertainty and adaptive complexity control},
  author={Jia, Gaoxiang and Appia, Vikram and Huang, Junzhou and Wang, Xinlei},
  journal={arXiv preprint arXiv:2607.05522},
  year={2026}
}

@inproceedings{chopra2026physgs,
  title={{PhysGS}: {Bayesian}-inferred {Gaussian} splatting for physical property estimation},
  author={Chopra, Samarth and Liang, Jing and Seneviratne, Gershom and Manocha, Dinesh},
  booktitle={Proceedings of the IEEE/CVF Conference on Computer Vision and Pattern Recognition},
  pages={18980--18990},
  year={2026}
}

@article{li2024variational,
  title={Variational multi-scale representation for estimating uncertainty in {3D} {Gaussian} splatting},
  author={Li, Ruiqi and Cheung, Yiu-ming},
  journal={Advances in Neural Information Processing Systems},
  volume={37},
  pages={87934--87958},
  year={2024}
}

@inproceedings{
van2024variational,
title={{Variational Bayes Gaussian Splatting}},
author={Toon Van de Maele and Ozan Catal and Alexander Tschantz and Christopher Buckley and Tim Verbelen},
booktitle={NeurIPS 2024 Workshop on Bayesian Decision-making and Uncertainty},
year={2024},
url={https://openreview.net/forum?id=Z4499q83Td}
}

@article{chen2026learning,
  title={{Learning graph beliefs for active radio mapping with decision-certified multi-step sensing}},
  author={Chen, Wangqian and Wang, Hao and Zhang, Yumeng and Bian, Chenghong and Chen, Junting and Zhang, Jun},
  journal={arXiv preprint arXiv:2610.37717},
  year={2026}
}

@article{lu2026active,
  title={Active perception for radio map reconstruction in uncharted {3D} air-ground environments},
  author={Lu, Wenlihan and Wen, Miaowen and Gao, Shijian},
  journal={arXiv preprint arXiv:2606.12844},
  year={2026}
}

@inproceedings{hoydis2023sionna,
  title={{Sionna RT}: Differentiable ray tracing for radio propagation modeling},
  author={Hoydis, Jakob and A{\"\i}t Aoudia, Fay{\c{c}}al and Cammerer, Sebastian and Nimier-David, Merlin and Binder, Nikolaus and Marcus, Guillermo and Keller, Alexander},
  booktitle={2023 IEEE Globecom Workshops (GC Wkshps)},
  pages={317--321},
  year={2023},
  organization={IEEE}
}

\end{document}